\documentclass[letterpaper]{article} 
\usepackage{aaai2027}  
\usepackage[hyphens]{url}  
\usepackage{graphicx} 
\usepackage{natbib}  
\usepackage{caption} 
\usepackage{algorithm}
\usepackage{algorithmic}

\usepackage{newfloat}
\usepackage{listings}
\DeclareCaptionStyle{ruled}{labelfont=normalfont,labelsep=colon,strut=off} 
\floatstyle{ruled}
\newfloat{listing}{tb}{lst}{}
\floatname{listing}{Listing}

\usepackage{booktabs}
\usepackage{amsmath}
\usepackage{amssymb}
\usepackage{array}

\newcommand{\modelname}{\textit{ForceMixer}}
\newcommand{\best}[1]{\textbf{#1}}
\newcommand{\snd}[1]{\underline{#1}}

\title{\modelname{}: Interaction-Regulated Token Mixing for Redundant Multi-Channel Time Series}
\author{
    Jun Ye,
    Yuting Li\corresponding
}
\affiliations{
    Bio-X Institutes, School of Life Sciences and Biotechnology, Shanghai Jiao Tong University\\
    jy3111@sjtu.edu.cn, liyuting1@sjtu.edu.cn
}

\begin{document}

\maketitle

\begin{abstract}
Multi-channel time series such as EEG, ECG, and EMG are commonly modeled by attention-based architectures that tokenize signal segments. Adjacent channels record similar waveforms, and even distant ones capture the same underlying sources, yielding many near-duplicate tokens. As attention averages each token over the others, this redundant majority dominates the mixing and dilutes the discriminative evidence carried by a few channels or brief intervals. To bridge this gap, we propose \modelname{}, an interaction-regulated token mixer inspired by the social force model. It recasts token updating as a particle system under three forces. A drive binds each token to its own evidence, an attraction gathers related tokens, and a repulsion separates near-duplicates, preserving global context without homogenizing local evidence. We further derive a closed-form relaxation that evaluates the interaction field at the initial token state, avoiding an explicit iterative rollout while retaining the $O(N^2)$ asymptotic scaling of attention. Across six multi-channel benchmarks, \modelname{} surpasses convolutional and attention-based models and remains competitive with recent state-of-the-art methods. Representation-level analysis shows that it aggregates related tokens selectively while maintaining higher representational diversity than standard mixing. By regulating token interaction intrinsically, \modelname{} provides an effective and interpretable inductive bias for redundant multi-channel time series.
\end{abstract}

\begin{links}
    \link{Code, Data \& Supplement}{https://github.com/junye988/ForceMixer}
\end{links}

\section{Introduction}

Multi-channel time series such as EEG, ECG, and EMG underpin clinical diagnosis and human--machine interaction~\cite{shih2012brain, alqudah2025review}. Modern approaches segment each signal into patches, treat the patches as tokens, and mix them with self-attention~\cite{wang2024medformer, nie2023time}. Yet these signals are inherently redundant. Adjacent electrodes share overlapping sources within one volume-conducted field and record near-identical waveforms~\cite{nunez2006electric}, so many tokens are near-duplicates. Since self-attention updates each token as a weighted average of all others, the redundant majority dominates that average. Evidence confined to a few channels or a brief interval, such as a focal spike or a transient arrhythmia, is averaged away.
 
This effect is a form of representation collapse driven by input redundancy. Existing remedies act after the mixing. PairNorm~\cite{zhao2020pairnorm} and ContraNorm~\cite{guo2023contranorm} insert a normalization layer that disperses representations once they have been averaged. The correction is global and fixed, so it does not distinguish which tokens should have been kept apart in the first place.

\begin{figure*}[t]
\centering
\includegraphics[width=\textwidth]{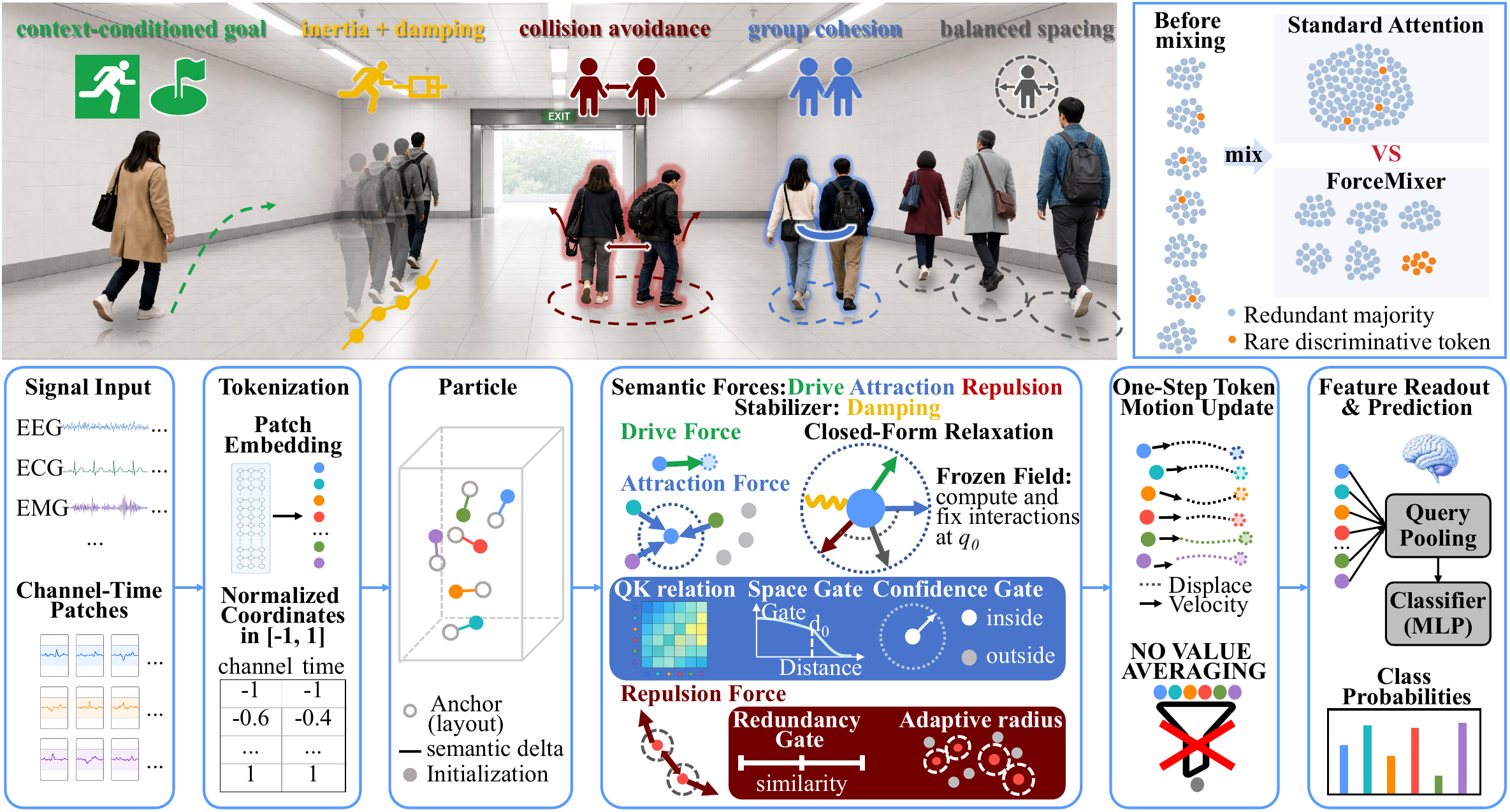}
\caption{Overview of \modelname{}. Top left: social-force analogy balancing drive, damping, cohesion, and collision avoidance. Top right: standard attention dilutes rare discriminative tokens, whereas \modelname{} preserves distinct clusters under redundancy. Bottom: channel--time patches become particles updated via one-step frozen-field relaxation without value averaging.}
\label{fig:fig1}
\end{figure*}

We take this cue from the \emph{social force model}~\cite{helbing1995social}, a classical account of crowd motion under simultaneous attraction and repulsion. We propose \modelname{}, a token mixer that treats each token as a particle and reads the update from where the particles settle. A drive binds a particle to its own evidence, an attraction gathers related particles, and a repulsion separates near-duplicates, as illustrated in Fig.~\ref{fig:fig1}. The attraction admits only tokens inside a confidence radius, following the \emph{bounded confidence} model~\cite{hegselmann2002opinion}, so related tokens consolidate while distinct groups stay apart. Representational diversity is thus preserved within the mixing rather than restored after it. We freeze the interaction field at the initial state and resolve the relaxation in closed form, which removes the iterative rollout and preserves the $O(N^2)$ asymptotic complexity of attention.
 
The main contributions of this work are summarized as follows:
 
\noindent$\bullet$ \textbf{A force-based interaction layer.} We recast token updating as an interacting particle system governed by drive, attraction, and repulsion, turning resistance to over-smoothing from an external correction into an intrinsic property of the mixing rule.
 
\noindent$\bullet$ \textbf{A closed-form formulation.} Freezing the interaction field at the initial state reduces the relaxation to a per-particle linear system. We solve it in closed form, so \modelname{} serves as a drop-in replacement for self-attention with the same $O(N^2)$ asymptotic scaling.
 
\noindent$\bullet$ \textbf{Comprehensive empirical evidence.} Across six EEG, ECG, and EMG benchmarks, \modelname{} surpasses strong baselines. Representation-level analysis and controlled studies further show that it aggregates selectively, preserves diversity, and remains robust as redundancy grows.

\section{Related Work}
 
\subsection{Social Force Model}
The social force model~\cite{helbing1995social} describes a pedestrian crossing a crowded space under several influences at once. The pedestrian advances toward an intended destination, yields ground to strangers who approach too closely, and stays near companions. Each influence enters as a force, and motion follows from their vector sum. Repulsion strengthens as individuals draw near, so the crowd settles where the forces balance and retains its spacing instead of converging to a single location. From such local rules alone, collective patterns such as lanes and clusters emerge~\cite{helbing2000simulating}.
 
\subsection{Bounded Confidence Model}
The bounded confidence model~\cite{hegselmann2002opinion} governs how opinions evolve within a population. An agent revises its position only toward those whose views fall within a confidence radius, and disregards the rest. Interaction is therefore selective. Agreement consolidates among similar agents, while groups separated beyond the radius remain distinct and never merge. The radius determines how many clusters persist at equilibrium, so a bounded threshold sustains diversity rather than driving the population to a single consensus~\cite{lorenz2007continuous}. This selective rule motivates the attraction gate of \modelname{}.

\subsection{Multi-Channel Time-Series Modeling}
EEG, ECG, and EMG recordings are multi-channel time series in which multiple
sensors observe a shared physiological process~\cite{shih2012brain, alqudah2025review}.
Their channels carry spatial and statistical dependencies whose form and
strength vary across modalities~\cite{nunez2006electric}. Convolutional
encoders such as TCN~\cite{bai2018empirical} and ResNet1D~\cite{ismail2019deep}
capture local temporal structure, and state-space models such as
Mamba~\cite{gu2023mamba} mix sequences in linear time. Attention-based models
differ mainly in how they construct tokens and how they organize interactions
across channels and time. PatchTST~\cite{nie2023time} tokenizes each channel
independently. Crossformer~\cite{zhang2023crossformer} attends across time and
across channels in two stages, and iTransformer~\cite{liu2024itransformer}
treats an entire channel as a single token. Models designed for biomedical
signals refine this construction further. Medformer~\cite{wang2024medformer}
builds channel tokens at multiple granularities,
MedGNN~\cite{fan2025medgnn} formulates spatiotemporal channel relations as
graphs, and SoftShape~\cite{liu2025softshape} organizes representations around
recurring temporal shapes. 

\subsection{Representation Collapse and Its Remedies}
Repeated token averaging gradually reduces feature diversity and leads to representation collapse as network depth increases~\cite{oono2020graph}. High inter-channel correlation generates abundant redundant tokens, making this issue prominent in multi-channel signal tasks.
General regularizers such as dropout~\cite{srivastava2014dropout} and weight decay ease collapse from the training optimization perspective. Another line of methods directly processes learned representations. PairNorm~\cite{zhao2020pairnorm} stabilizes pairwise feature distances across all layers, while ContraNorm~\cite{guo2023contranorm} enhances feature dispersion via contrastive objectives. The severity of collapse is measurable. Pairwise cosine similarity reflects token likeness, and effective rank~\cite{roy2007effective} measures spanned dimensionality.

\noindent\textbf{Remark 1.} Representation collapse concerns the loss of feature diversity across tokens and layers~\cite{oono2020graph, dong2021attention}, and differs from mode collapse, which concerns the loss of output diversity in generative models~\cite{goodfellow2014generative}. Its relation to accuracy is not monotone, since successive nonlinear transformations may homogenize representations and still fold them into a more separable space. Collapse is therefore pronounced where redundant inputs let it dominate the representation, as in the multi-channel signals studied here.

\section{Method}

\modelname{} recasts token mixing as an interacting particle system. A multi-channel signal $\mathbf{X}\in\mathbb{R}^{C\times T}$ is first mapped by a tokenizer into $N$ tokens $\mathbf{H}=[\mathbf{h}_1,\dots,\mathbf{h}_N]\in\mathbb{R}^{N\times d}$. Each token is placed as a particle in a position space of dimension $d_q < d$, where three forces act on it. They mirror the goal-seeking, companion-attraction, and collision-avoidance terms of the social force model. The particles relax toward a balance of these forces, and the resulting displacement is read back as the token update. The force layer replaces self-attention within a standard pre-norm block.

\subsection{Force Construction}
 
\noindent\textbf{Particle Initialization.} The forces act on positions, so every token first receives one. A separate position space with $d_q\ll d$ decouples the interaction geometry from the feature space and keeps all pairwise distances low-dimensional. Token $\mathbf{h}_i$ becomes a particle at $\mathbf{q}_i\in\mathbb{R}^{d_q}$, whose starting position combines a learnable anchor with a content-dependent offset,
\begin{equation}
\mathbf{q}_i^{0}
=
\mathrm{LN}\!\left(\mathbf{a}_i+s\tanh(\mathbf{W}_p\mathbf{h}_i)\right),
\end{equation}
where $\mathbf{a}_i\in\mathbb{R}^{d_q}$ is the $i$-th row of a learnable anchor table $\mathbf{A}\in\mathbb{R}^{N\times d_q}$ shared across inputs, $\mathbf{W}_p$ a linear projection, $s$ a learnable scale, and $\mathrm{LN}$ layer normalization. The table encodes the fixed layout of the channel and patch grid, while the offset carries the content of the current input.
 
\noindent\textbf{Drive Force.} The drive holds each particle near its own evidence. Every particle receives a goal position $\mathbf{g}_i\in\mathbb{R}^{d_q}$ formed from its token and the sequence context, and the drive force $\mathbf{F}_i^{\mathrm{drv}}$ pulls it toward that goal,
\begin{equation}
\begin{aligned}
\mathbf{g}_i
&=
\mathbf{q}_i^{0}
+
\tanh\!\left(\mathrm{MLP}\!\left([\mathbf{h}_i,\mathbf{c}]\right)\right),
\\
\mathbf{F}_i^{\mathrm{drv}}
&=
k_g\!\left(\mathbf{g}_i-\mathbf{q}_i\right),
\end{aligned}
\end{equation}
where $\mathbf{c}=\frac{1}{N}\sum_{j}\mathbf{h}_j$ is the mean token, $[\cdot,\cdot]$ denotes concatenation, and $k_g>0$ is a learnable stiffness. The goal is defined relative to the starting position, so the drive restores a particle displaced by its neighbors.
 
\noindent\textbf{Attraction Force.} Attraction gathers related particles and lets them exchange information. Each neighbor contributes with a weight $w_{ij}$, and the force sums these contributions,
\begin{equation}
\begin{aligned}
w_{ij}
&=
\alpha_{ij}G_{ij}C_{ij},
\\
\mathbf{F}_i^{\mathrm{att}}
&=
\sum_{j}
w_{ij}\,
\mathbf{W}_a\!\left(\mathbf{q}_j-\mathbf{q}_i\right),
\end{aligned}
\end{equation}
where $\mathbf{W}_a$ is a linear projection. The three factors gate the interaction in three different spaces,
\begin{equation}
\begin{aligned}
\alpha_{ij}
&=
\mathrm{softmax}_j\!\left(\langle\mathbf{W}_Q\mathbf{h}_i,\mathbf{W}_K\mathbf{h}_j\rangle\right),
\\
G_{ij}
&=
\exp\!\left(-d_{ij}^{2}/2\sigma^{2}\right),
\\
C_{ij}
&=
\mathrm{sigmoid}\!\left(\left(\varepsilon_i-\delta_{ij}\right)/\tau_c\right).
\end{aligned}
\end{equation}
The relation score $\alpha_{ij}$ grades task relevance in the feature space, using queries and keys with the usual scaling. The spatial gate $G_{ij}$ bounds the interaction range in the position space, decaying with the particle distance $d_{ij}=\|\mathbf{q}_i-\mathbf{q}_j\|$ over a learnable bandwidth $\sigma$. The confidence gate $C_{ij}$ applies a radius in the semantic space, thresholding the cosine distance $\delta_{ij}$ under a learnable projection at a per-token radius $\varepsilon_i$, set to the $\kappa$-quantile of $\{\delta_{ij}\}_j$ with a small temperature $\tau_c$. Attraction therefore acts on the nearest $\kappa$ fraction rather than on all tokens.
 
\noindent\textbf{Repulsion Force.} Repulsion separates near-duplicate particles. Each pair receives a personal-space radius $r_{ij}$, and $\mathbf{F}_i^{\mathrm{rep}}$ pushes them apart when their distance falls below it,
\begin{equation}
\mathbf{F}_i^{\mathrm{rep}}
=
\frac{k_r}{N-1}
\sum_{j}
D_{ij}\,
\exp\!\left(\left(r_{ij}-d_{ij}\right)/\rho\right)
\frac{\mathbf{q}_i-\mathbf{q}_j}{d_{ij}},
\end{equation}
where $k_r>0$ is a learnable stiffness, $\rho$ a decay length, and the last factor a unit vector pointing away from the neighbor. The sum is taken over $j\neq i$ and averaged over the $N-1$ neighbors, which keeps repulsion on the scale of attraction. Both the gate $D_{ij}$ and the radius $r_{ij}$ follow the content redundancy,
\begin{equation}
\begin{aligned}
D_{ij}
&=
\mathrm{sigmoid}\!\left(\left(\cos(\mathbf{h}_i,\mathbf{h}_j)-m_0\right)/\tau_d\right),
\\
r_{ij}
&=
r_0\!\left(1+\eta D_{ij}\right),
\end{aligned}
\end{equation}
where $D_{ij}$ rises toward one as two tokens coincide, with a learnable midpoint $m_0$ and a small temperature $\tau_d$, and the radius widens from $r_0$ at rate $\eta$. Repulsion is thus strongest for near-duplicates and negligible for distinct tokens.
 
\subsection{Particle Dynamics}
Following the social force model, each particle accelerates under the three forces and a linear damping,
\begin{equation}
\begin{aligned}
m\dot{\mathbf{v}}_i
&=
\mathbf{F}_i^{\mathrm{drv}}
+
\mathbf{F}_i^{\mathrm{att}}
+
\mathbf{F}_i^{\mathrm{rep}}
-
\gamma\mathbf{v}_i,
\\
\dot{\mathbf{q}}_i
&=
\mathbf{v}_i,
\end{aligned}
\end{equation}
where $m>0$ is a learnable mass and $\gamma>0$ a learnable damping coefficient. Every particle starts at rest from $\mathbf{q}_i^{0}$. The forces are evaluated at the current positions, so every quantity built from $\mathbf{q}$ evolves along the trajectory. The relation score $\alpha_{ij}$, the confidence gate $C_{ij}$, the redundancy
gate $D_{ij}$ and the personal-space radius $r_{ij}$ derive from the tokens and
stay fixed.
 
\subsection{Closed-Form Solution}
Integrating the dynamics with $S$ semi-implicit Euler steps gives
\begin{equation}
\begin{aligned}
\mathbf{v}_i^{s+1}
&=
\frac{\mathbf{v}_i^{s}+\Delta t\,\mathbf{F}_i^{s}/m}
{1+\Delta t\,\gamma/m},
\\
\mathbf{q}_i^{s+1}
&=
\mathbf{q}_i^{s}+\Delta t\,\mathbf{v}_i^{s+1},
\end{aligned}
\end{equation}
where $\Delta t$ is the step size and $\mathbf{F}_i^{s}$ the total force at the current positions. All pairwise distances are recomputed at every step, so the rollout costs $S$ interactions of $O(N^{2})$.
 
We instead freeze the interaction field at the initial configuration. Only the position-dependent terms are affected, as the feature-derived gates are already constant along the trajectory. Each force is evaluated once at $\mathbf{q}^{0}$, written $\mathbf{F}_i^{x,0}$
for $x\in\{\mathrm{drv},\mathrm{att},\mathrm{rep}\}$, and is characterized by an
effective positive scalar stiffness,
\begin{equation}
\begin{aligned}
k_{\mathrm{drv}}^{i}
&=
k_g,
\qquad
k_{\mathrm{att}}^{i}
=
\sum_{j\neq i}w_{ij}^{0},
\\
k_{\mathrm{rep}}^{i}
&=
\frac{k_r}{N-1}
\sum_{j\neq i}
D_{ij}
\exp\!\left(
\frac{r_{ij}-d_{ij}^{0}}{\rho}
\right),
\end{aligned}
\end{equation}
where the superscript $0$ marks evaluation at the initial positions. The drive stiffness is constant, whereas the attraction and repulsion stiffnesses accumulate over the neighbors admitted by their gates.
 
Each force then becomes a spring toward a fixed target,
\begin{equation}
\widehat{\mathbf{F}}_i^{x}(\mathbf{q}_i)
=
k_x^{i}
\left(
\mathbf{t}_i^{x}-\mathbf{q}_i
\right),
\qquad
\mathbf{t}_i^{x}
=
\mathbf{q}_i^{0}
+
\frac{\mathbf{F}_i^{x,0}}{k_x^{i}},
\end{equation}
which preserves the direction and magnitude of every force at $\mathbf{q}^{0}$ and turns the coupled system into a per-particle linear field. The drive target is the goal $\mathbf{g}_i$, the attraction target a point displaced toward the projected mean of the admitted neighbors, and the repulsion target clear of near-duplicates.
 
Over a relaxation horizon $\tau$, the velocity is approximated by $(\mathbf{q}_i^{\ast}-\mathbf{q}_i^{0})/\tau$ and the acceleration by $(\mathbf{q}_i^{\ast}-\mathbf{q}_i^{0})/\tau^{2}$. The frozen field then leaves a balance between the three springs and an inertial pull toward the initial position, whose solution is
\begin{equation}
\mathbf{q}_i^{\ast}
=
\frac{
\beta\mathbf{q}_i^{0}
+
\sum_x k_x^{i}\mathbf{t}_i^{x}
}{
\beta+\sum_x k_x^{i}
},
\qquad
\beta
=
\frac{m}{\tau^{2}}
+
\frac{\gamma}{\tau}.
\end{equation}
The inertial stiffness $\beta$ sets how much of the initial state the update retains. Only this combination of $m$, $\gamma$, and $\tau$ enters, so $\beta$ is learned as a single positive scalar. Substituting $k_x^{i}\mathbf{t}_i^{x}=k_x^{i}\mathbf{q}_i^{0}+\mathbf{F}_i^{x,0}$ gives the compact form $\mathbf{q}_i^{\ast}=\mathbf{q}_i^{0}+\big(\sum_x\mathbf{F}_i^{x,0}\big)\big/\big(\beta+\sum_x k_x^{i}\big)$, so the displacement follows the net initial force and is damped by the total stiffness. All pairwise quantities are evaluated once, and the update costs one $O(N^{2})$ interaction rather than $S$.
 
\noindent\textbf{Remark 2.} The closed form evaluates the interaction field at $\mathbf{q}^{0}$ and resolves the horizon $\tau$ in one step. It yields a damped step toward the frozen equilibrium, whose length is set by $\beta$.
 
\subsection{Mixing Block}
The relaxed positions are read back into the feature space as the token update,
\begin{equation}
\Delta\mathbf{h}_i
=
\lambda_q\mathbf{W}_q\Delta\mathbf{q}_i
+
\lambda_e\mathbf{W}_e\!\left(\mathbf{g}_i-\mathbf{q}_i^{\ast}\right),
\end{equation}
where $\Delta\mathbf{q}_i=\mathbf{q}_i^{\ast}-\mathbf{q}_i^{0}$ is the displacement and $\mathbf{g}_i-\mathbf{q}_i^{\ast}$ the residual to the goal. The coefficients $\lambda_q$ and $\lambda_e$ are learnable, and $\mathbf{W}_q$ and $\mathbf{W}_e$ project back to the feature dimension. The two terms report where the particle settled and how far it remains from its own evidence.
 
Writing $\mathrm{ForceMix}(\cdot)$ for the force layer that maps normalized tokens to $\Delta\mathbf{h}$, each block follows the pre-norm layout,
\begin{equation}
\begin{aligned}
\mathbf{H}
&\leftarrow
\mathbf{H}+\mathrm{ForceMix}\!\left(\mathrm{LN}(\mathbf{H})\right),
\\
\mathbf{H}
&\leftarrow
\mathbf{H}+\mathrm{FFN}\!\left(\mathrm{LN}(\mathbf{H})\right),
\end{aligned}
\end{equation}
so \modelname{} replaces the attention sublayer without further changes.

\section{Experiments}

\begin{table*}[tb]
\centering
\small
\setlength{\tabcolsep}{4pt}
\begin{tabular*}{\textwidth}{@{\extracolsep{\fill}}l cc cc cc cc@{}}
\toprule
& \multicolumn{2}{c}{HMC}
& \multicolumn{2}{c}{ISRUC-S3}
& \multicolumn{2}{c}{PTB-XL}
& \multicolumn{2}{c}{NinaPro} \\
\cmidrule(lr){2-3}
\cmidrule(lr){4-5}
\cmidrule(lr){6-7}
\cmidrule(lr){8-9}
Method & BAcc & WF1 & BAcc & WF1 & BAcc & WF1 & BAcc & WF1 \\
\midrule

\multicolumn{9}{@{}l}{\textit{Convolutional}} \\

TCN
& 75.8\,$\pm$\,0.6 & 79.8
& 72.8\,$\pm$\,6.4 & 70.6
& 75.9\,$\pm$\,0.4 & 64.5
& 81.6\,$\pm$\,0.7 & 81.6 \\

ResNet1D
& 74.3\,$\pm$\,0.5 & 78.3
& 75.8\,$\pm$\,2.0 & 75.6
& 75.4\,$\pm$\,0.7 & 64.0
& 83.4\,$\pm$\,0.5 & 83.4 \\

\midrule
\multicolumn{9}{@{}l}{\textit{Attention-based}} \\

Transformer
& 74.6\,$\pm$\,0.6 & 79.8
& 68.6\,$\pm$\,0.3 & 69.3
& 75.8\,$\pm$\,0.4 & 66.8
& 80.9\,$\pm$\,0.8 & 80.9 \\

PatchTST
& 73.7\,$\pm$\,0.2 & 78.5
& 75.1\,$\pm$\,0.2 & \snd{76.9}
& 76.6\,$\pm$\,0.8 & 67.4
& 84.2\,$\pm$\,0.5 & 84.2 \\

Crossformer
& 73.6\,$\pm$\,0.2 & 79.2
& 61.0\,$\pm$\,0.8 & 63.8
& 50.0\,$\pm$\,0.0 & 45.2
& 79.8\,$\pm$\,1.0 & 79.8 \\

iTransformer
& 74.2\,$\pm$\,0.4 & 80.0
& 35.5\,$\pm$\,2.0 & 39.5
& 69.4\,$\pm$\,0.0 & 57.3
& 78.6\,$\pm$\,1.0 & 78.6 \\

\midrule
\multicolumn{9}{@{}l}{\textit{Anti-over-smoothing}} \\

\quad + PairNorm
& 44.6\,$\pm$\,0.8 & 51.9
& 49.0\,$\pm$\,2.5 & 50.8
& 61.1\,$\pm$\,3.4 & 49.8
& 72.1\,$\pm$\,1.2 & 72.1 \\

\quad + ContraNorm
& 74.6\,$\pm$\,0.1 & 79.8
& 63.5\,$\pm$\,15.2 & 62.5
& 75.5\,$\pm$\,0.4 & 66.2
& 82.2\,$\pm$\,0.8 & 82.2 \\

\midrule
\multicolumn{9}{@{}l}{\textit{State-space}} \\

Mamba
& \snd{75.8}\,$\pm$\,0.3 & \snd{80.4}
& 72.6\,$\pm$\,1.3 & 74.6
& \snd{79.9}\,$\pm$\,0.5 & \best{71.8}
& 84.9\,$\pm$\,0.6 & 84.9 \\

\midrule
\multicolumn{9}{@{}l}{\textit{Recent medical time-series models}} \\

Medformer
& 73.8\,$\pm$\,1.4 & 78.6
& 61.7\,$\pm$\,3.4 & 63.3
& 79.7\,$\pm$\,0.4 & 71.4
& 82.9\,$\pm$\,0.6 & 82.9 \\

MedGNN
& 50.1\,$\pm$\,3.5 & 56.1
& 71.4\,$\pm$\,0.2 & 73.4
& 69.1\,$\pm$\,1.0 & 56.8
& 77.4\,$\pm$\,1.0 & 77.4 \\

SoftShape
& 75.2\,$\pm$\,0.5 & 80.4
& \snd{77.0}\,$\pm$\,1.6 & 76.4
& 74.9\,$\pm$\,0.7 & 63.3
& \snd{85.8}\,$\pm$\,0.7 & \snd{85.8} \\

\midrule

\textbf{\modelname}
& \best{76.7}\,$\pm$\,0.9 & \best{81.0}
& \textbf{80.4}\,$\pm$\,1.9 & \textbf{84.4}
& \best{80.5}\,$\pm$\,0.5 & \snd{71.7}
& \best{87.1}\,$\pm$\,0.5 & \best{87.0} \\

\bottomrule
\end{tabular*}

\caption{
Main results on multi-channel time-series classification.
All values are percentages over 10 seeds under identical
preprocessing, splits, and training budget. BAcc is reported as
mean $\pm$ standard deviation, whereas WF1 reports the mean. Anti-over-smoothing entries
apply the corresponding module to the Transformer backbone.
Best in \textbf{bold}, second best \snd{underlined}.
}
\label{tab:main}
\end{table*}

\begin{table}[tb]
\centering
\small
\setlength{\tabcolsep}{3pt}
\begin{tabular*}{\columnwidth}{@{\extracolsep{\fill}}l cc cc@{}}
\toprule
& \multicolumn{2}{c}{CHB-MIT} & \multicolumn{2}{c}{TUAB} \\
\cmidrule(lr){2-3}\cmidrule(lr){4-5}
Method & BAcc & AUPRC & BAcc & AUPRC \\
\midrule
\multicolumn{5}{@{}l}{\textit{Convolutional}} \\
TCN
& 65.5\,$\pm$\,1.4 & 23.9
& 78.4\,$\pm$\,0.2 & 85.4 \\
ResNet1D
& 66.8\,$\pm$\,1.3 & 25.5
& 79.3\,$\pm$\,0.1 & 86.9 \\
\midrule
\multicolumn{5}{@{}l}{\textit{Attention-based}} \\
Transformer
& 63.9\,$\pm$\,1.6 & 23.0
& 77.4\,$\pm$\,0.2 & 85.2 \\
PatchTST
& 68.3\,$\pm$\,1.5 & 24.9
& 75.9\,$\pm$\,0.4 & 83.0 \\
Crossformer
& 62.3\,$\pm$\,1.8 & 21.1
& 73.1\,$\pm$\,1.2 & 77.9 \\
iTransformer
& 61.0\,$\pm$\,2.0 & 19.7
& 74.5\,$\pm$\,0.5 & 78.6 \\
\midrule
\multicolumn{5}{@{}l}{\textit{Anti-over-smoothing}} \\
\quad + PairNorm
& 57.6\,$\pm$\,2.2 & 14.6
& 72.1\,$\pm$\,0.9 & 76.1 \\
\quad + ContraNorm
& 65.6\,$\pm$\,1.5 & 24.7
& 77.1\,$\pm$\,0.3 & 85.0 \\
\midrule
\multicolumn{5}{@{}l}{\textit{State-space}} \\
Mamba
& 70.9\,$\pm$\,1.4 & 28.0
& 76.0\,$\pm$\,1.0 & 80.2 \\
\midrule
\multicolumn{5}{@{}l}{\textit{Recent medical time-series models}} \\
Medformer
& 69.6\,$\pm$\,1.5 & 26.7
& 77.1\,$\pm$\,0.4 & 84.3 \\
MedGNN
& 60.5\,$\pm$\,2.1 & 18.7
& 64.7\,$\pm$\,1.3 & 65.3 \\
SoftShape
& \snd{72.2}\,$\pm$\,1.3 & \textbf{30.2}
& \snd{80.2}\,$\pm$\,0.4 & \snd{87.2} \\
\midrule
\textbf{\modelname{}}
& \textbf{75.5}\,$\pm$\,1.7 & \snd{28.3}
& \textbf{81.2}\,$\pm$\,0.6 & \textbf{88.8} \\
\bottomrule
\end{tabular*}
\caption{Results on the two binary benchmarks, where the positive class is rare in
CHB-MIT. BAcc: balanced accuracy; AUPRC: area under the precision--recall
curve.
BAcc is reported as mean $\pm$ standard deviation, whereas AUPRC
reports the mean. Best in \textbf{bold}, second best \snd{underlined}.}
\label{tab:binary}
\end{table}

\subsection{Datasets}
We evaluate on six multi-channel benchmarks covering EEG, ECG, and EMG. HMC~\cite{alvarezestevez2022hmc} and ISRUC-S3~\cite{khalighi2016isruc} are polysomnography recordings for five-class sleep staging. PTB-XL~\cite{wagner2020ptbxl} provides 12-lead ECG for diagnostic superclass classification. NinaPro~\cite{atzori2014electromyography} provides surface EMG for hand gesture recognition. CHB-MIT~\cite{shoeb2010application} contains 23-channel scalp EEG for seizure detection. TUAB~\cite{obeid2016temple,lopez2017automated} contains clinical EEG for normal versus abnormal classification. HMC, ISRUC-S3 and NinaPro are multi-class, PTB-XL is multi-label, and CHB-MIT and TUAB are binary. CHB-MIT carries a rare positive class. All splits are subject-independent, so no subject appears in both training and test.

\subsection{Baselines}
We compare against twelve baselines in five groups. Convolutional encoders are TCN~\cite{bai2018empirical} and ResNet1D~\cite{ismail2019deep}. Attention-based models are Transformer~\cite{vaswani2017attention}, PatchTST~\cite{nie2023time}, Crossformer~\cite{zhang2023crossformer}, and iTransformer~\cite{liu2024itransformer}. Anti-over-smoothing entries insert PairNorm~\cite{zhao2020pairnorm} or ContraNorm~\cite{guo2023contranorm} into the Transformer backbone, which isolates the effect of correcting representations after mixing. Mamba~\cite{gu2023mamba} represents state-space mixing. Medformer~\cite{wang2024medformer}, MedGNN~\cite{fan2025medgnn}, and SoftShape~\cite{liu2025softshape} are recent models that report state-of-the-art results on the biomedical benchmarks considered here.

\subsection{Implementation}
All models share the same preprocessing, splits, tokenizer, and training budget, so the comparison isolates the token mixer. Each recording is segmented into fixed-length windows and patched into $N$ tokens. \modelname{} uses $L=12$ layers with feature dimension $d=256$ and position dimension $d_q=64$. The confidence quantile is $\kappa=0.30$ with temperature $\tau_c=0.08$, and the base personal-space radius is $r_0=0.75$. The mass, damping, goal stiffness, repulsion stiffness, and attraction bandwidth are learnable and constrained positive by floors of $0.05$, $0.01$, $0.01$, $0.01$, and $0.05$. The closed-form solver is used throughout, and the iterative solver of Table~\ref{tab:efficiency} runs $S=32$ steps at $\Delta t=0.25$. Training uses AdamW at learning rate $6\times10^{-4}$, weight decay $10^{-3}$, and coefficients $(0.9,0.99)$. The schedule is cosine, and training stops early on the validation split. Gradients are clipped at norm $1.0$, and the label smoothing is $0.05$. Every result is the mean and standard deviation over ten seeds. 
 
\subsection{Metrics}
The first four benchmarks report balanced accuracy (BAcc) and weighted F1 (WF1). PTB-XL is multi-label, so its BAcc is averaged over the superclasses and its WF1 computed over the label indicator matrix, both at threshold $0.5$. Binary benchmarks report BAcc and the area under the precision--recall curve (AUPRC). Representation diagnostics are computed on the normalized tokens of each layer and comprise the mean pairwise cosine similarity, the normalized effective rank~\cite{roy2007effective}, and the crowding ratio, the fraction of off-diagonal token pairs with cosine similarity above $0.85$.

\begin{figure}[tb]
\centering
\includegraphics[width=\columnwidth]{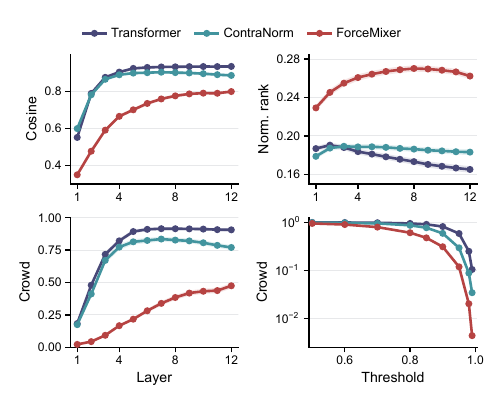}
\caption{Representation diagnostics on PTB-XL. Top left, top right and bottom left: cosine similarity, normalized effective rank and crowding ratio across layers. Bottom right: crowding ratio across cosine-similarity thresholds.}
\label{fig:representation_analysis}
\end{figure}

\begin{figure}[!t]
\centering
\includegraphics[width=\columnwidth]{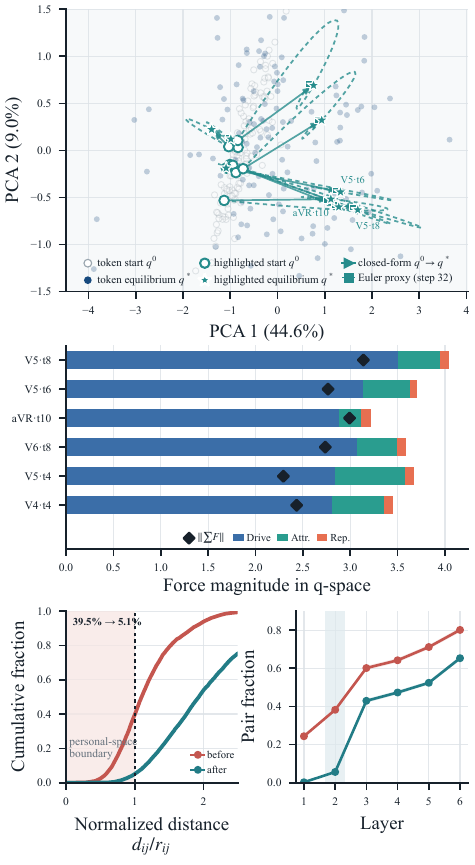}
\caption{Token-level mixing on PTB-XL. Top: PCA projection of particle positions at $\mathbf{q}^{0}$ and $\mathbf{q}^{\ast}$, with solid arrows for closed-form displacements and dashed curves for the $32$-step Euler trajectories. Middle: magnitudes of the three force components and of the resultant for the highlighted tokens. Bottom left: cumulative distributions of $d_{ij}/r_{ij}$ at $\mathbf{q}^{0}$ and $\mathbf{q}^{\ast}$, with $1$ marking the personal-space boundary. Bottom right: fraction of pairs with $d_{ij}<r_{ij}$ across layers.}
\label{fig:ptbxl_token_force_mechanism}
\end{figure}

\section{Results}
\subsection{Task Performance}
Tables~\ref{tab:main} and~\ref{tab:binary} report the six benchmarks. \modelname{} achieves the highest balanced accuracy on every benchmark, exceeding the strongest baseline by $0.6$--$3.4$ points and the Transformer by $2.1$--$11.8$. The second-best method varies by benchmark, SoftShape on four and Mamba on two, so no baseline stays uniformly competitive across EEG, ECG and EMG. \modelname{}, the Transformer and both anti-over-smoothing variants share the tokenizer, backbone and training budget, so the gain is attributable to the mixing rule. Post-hoc dispersion does not reproduce it. PairNorm falls below the Transformer on all six benchmarks and ContraNorm stays within $1.7$ points on five.

\subsection{Ablation}
\begin{table}[!b]
\centering
\small
\setlength{\tabcolsep}{3pt}
\begin{tabular*}{\columnwidth}{@{\extracolsep{\fill}}lcccc@{}}
\toprule
Variant & HMC & PTB-XL & CHB-MIT & Crowd \\
\midrule
Full \modelname{}
& \textbf{76.7}
& \textbf{80.5}
& \textbf{75.5}
& 16.3 \\
\midrule
w/o drive
& 75.8 & 79.4 & 74.2 & 14.6 \\

w/o attraction
& 74.9 & 78.6 & 73.2 & 10.3 \\

w/o repulsion
& 72.3 & 75.2 & 69.5 & 46.7 \\

w/o inertial stiffness
& 75.4 & 79.0 & 73.8 & 23.2 \\

w/o bounded confidence
& 74.4 & 77.9 & 72.0 & 27.7 \\

w/o redundancy gate
& 73.5 & 76.8 & 70.8 & 34.1 \\
\midrule
Iterative solver
& 75.0 & 79.8 & 75.3 & 18.6 \\
\bottomrule
\end{tabular*}
\caption{Ablation of force components and the solver. HMC, PTB-XL and CHB-MIT report balanced accuracy (BAcc). Crowd is the crowding ratio (\%) at threshold $0.85$, averaged over the twelve layers and the three benchmarks. All entries are means over ten seeds, and the standard deviations are reported in the online supplement.}
\label{tab:ablation}
\end{table}
Table~\ref{tab:ablation} isolates the three forces, the two gates, the inertial stiffness and the solver. Every variant degrades balanced accuracy on all three benchmarks. Repulsion is the most consequential component, costing $4.4$--$6.0$ points and raising crowding from $16.3$ to $46.7$. Removing a gate while retaining its force is likewise damaging. An unrestricted confidence radius costs $2.3$--$3.5$ points and an ungated repulsion $3.2$--$4.7$, with crowding rising to $27.7$ and $34.1$. Both exceed the loss from removing the drive ($0.9$--$1.3$) or the attraction ($1.8$--$2.3$) altogether. Crowding and accuracy are not monotonically related. Removing the attraction yields the lowest crowding of any variant ($10.3$ against $16.3$) yet loses $1.8$--$2.3$ points, so dispersion characterizes the mixing rather than serving as an objective, consistent with Remark~1. The closed-form solver exceeds the $32$-step rollout by $0.2$--$1.7$ points at $8.7\times$ lower latency (Table~\ref{tab:efficiency}), so freezing the field preserves the behavior of the relaxation. Hyperparameter sweeps ($0.1\times$--$10\times$ for $r_0,\eta,\sigma$; $\kappa\in\{0.15,0.30,0.60\}$) change BAcc by at most $0.55$ pp (all n.s.), and matching Transformer's parameter count yields no significant gain (full sensitivity, low-redundancy FordA, and mechanism analyses are provided in the online supplement).

\subsection{Representation Diagnostics}
Fig.~\ref{fig:representation_analysis} tracks the three diagnostics across the twelve layers on PTB-XL. Cosine similarity rises with depth for all models, and \modelname{} stays below both baselines at every layer, reaching $0.80$ at the final layer against $0.93$ and $0.89$. The effective rank separates the models qualitatively. It declines from $0.19$ to $0.17$ for the Transformer, stays near $0.18$ for ContraNorm and rises to $0.27$ for \modelname{}. Post-hoc dispersion arrests the loss of representational dimensionality whereas regulating the interaction recovers it. Crowding follows the same ordering, saturating above $90\%$, peaking at $83\%$ and rising to $47\%$. The threshold sweep localizes this reduction. ContraNorm tracks the Transformer below $0.8$ while \modelname{} is already separated, and at the strictest threshold retains $0.4\%$ of pairs against $3.5\%$ and $10.5\%$. Separation concentrates among near-duplicates rather than acting uniformly, as intended by the redundancy gate $D_{ij}$.

\subsection{Internal Mechanism}
Fig.~\ref{fig:ptbxl_token_force_mechanism} inspects the position space of one block on PTB-XL, before the displacement is read back into the feature space. The closed-form displacement and the $32$-step rollout carry each highlighted particle into the same neighborhood, the rollout along a curved trajectory, supporting Remark~2. Particles starting in the same crowded region do not move uniformly. Near-duplicates separate while related tokens consolidate, reproducing the coexisting aggregation and dispersal of the social force model. The drive dominates every highlighted token, followed by attraction and repulsion, and the resultant stays below their sum, so the terms partially oppose one another. The update reduces the fraction of pairs with $d_{ij}<r_{ij}$ from $39.5\%$ to $5.1\%$, and the reduction holds at every layer.

\subsection{Redundancy Analysis}
Table~\ref{tab:redundancy} reports a synthetic five-class task in which only the label-independent nuisance channels are replicated by a factor of $k$. The informative channels and the labels are identical across factors, so token redundancy grows at fixed information content. All methods are comparable at $k=1$. The baselines then degrade steadily and lose $10.1$--$31.3$ points over the sweep, whereas \modelname{} loses $2.0$ and its margin widens from $0.3$ to $8.7$ points. Since no information is added or removed across factors, redundancy alone degrades accuracy, and \modelname{} is robust to redundant channels and to the duplicated tokens they produce.

\begin{table}[tb]
\centering
\small
\setlength{\tabcolsep}{4pt}
\begin{tabular*}{\columnwidth}{@{\extracolsep{\fill}}lcccc@{}}
\toprule
Method & $\times 1$ & $\times 4$ & $\times 8$ & $\times 12$ \\
\midrule
Transformer
& 87.5 & 77.7 & 76.6 & 76.6 \\
ContraNorm
& 87.2 & 78.1 & 77.9 & 77.1 \\
Medformer
& 82.4 & 68.3 & 51.8 & 51.1 \\
\textbf{\modelname}
& \textbf{87.8} & \textbf{84.7} & \textbf{84.7} & \textbf{85.8} \\
\midrule
$\Delta$ over best baseline shown
& $+$0.3 & $+$6.6 & $+$6.8 & $+$8.7 \\
\bottomrule
\end{tabular*}
\caption{Nuisance-redundancy experiment on a synthetic five-class task. Label-independent nuisance channels are replicated by a factor of $k$. Balanced accuracy (\%), mean over ten seeds. $\Delta$ is the margin over the best baseline shown.}
\label{tab:redundancy}
\end{table}

\subsection{Efficiency and Complexity}
Table~\ref{tab:efficiency} reports cost on PTB-XL under identical device, batch size and input geometry. Both solvers use the same parameters. The closed-form update reduces FLOPs by $1.8\times$, memory by $11\times$ and latency by $8.7\times$ relative to the $32$-step rollout, since it evaluates one interaction per layer rather than $S$. Against the Transformer it uses $1.9\times$ the parameters, $2.2\times$ the FLOPs and $5.9\times$ the latency. This overhead comes from the projection into the position space and from the three forces and their gates on the same $N\times N$ grid, all constant factors on the pairwise term, so \modelname{} retains the $O(N^{2})$ per-layer complexity of attention.

\begin{table}[tb]
\centering
\small
\setlength{\tabcolsep}{3pt}
\begin{tabular*}{\columnwidth}
{@{\extracolsep{\fill}}lcccc@{}}
\toprule
Method
& \shortstack{Par.\\(M)}
& \shortstack{FLOPs\\(G)}
& \shortstack{Mem\\(GB)}
& \shortstack{Inf.\\(ms/b)} \\
\midrule
Transformer
& 2.47 & 0.59 & 0.062 & 2.99 \\

PatchTST
& 2.42 & 0.58 & 0.061 & 3.88 \\

Medformer
& 9.95 & 0.30 & 0.206 & 10.30 \\

Mamba
& 2.72 & 0.64 & 0.067 & 4.45 \\
\midrule
\modelname{} (iterative)
& 4.71 & 2.35 & 1.622 & 152.43 \\

\textbf{\modelname{} (closed-form)}
& 4.71 & 1.28 & 0.148 & 17.51 \\
\bottomrule
\end{tabular*}
\caption{Efficiency on PTB-XL under identical device, batch size, and input geometry. The closed-form solver substantially reduces the cost of the $32$-step rollout while preserving the $O(N^2)$ asymptotic complexity of attention.}
\label{tab:efficiency}
\end{table}

\section{Discussion and Conclusion}
Redundant multi-channel time series yield near-duplicate tokens that dominate
weighted averaging and dilute sparse evidence. \modelname{} reformulates token
mixing as an interacting particle system in which a drive, a gated attraction
and a gated repulsion govern aggregation and separation within the mixing
rather than after it. Freezing the interaction field admits a closed-form
solution, so the layer substitutes for self-attention at the same asymptotic
cost. Across six EEG, ECG and EMG benchmarks it attains the highest balanced
accuracy. The representation diagnostics show higher effective rank and lower
crowding, and its margin widens as redundancy grows.

\noindent\textbf{Limitations.} \modelname{} is not a general-purpose
substitute for attention. Homogenized representations may remain separable
(Remark~1), so resistance to collapse is not universally beneficial. The prior
is effective where input redundancy dominates and discriminative evidence is
sparse, which multi-channel physiological signals exemplify. Whether other
modalities meet this condition is left to future work.

\section*{Acknowledgments}
This work was supported in part by funding from Shanghai Yunhongjin Technology Co., Ltd.; Hubei Qianjiang Pharmaceutical Co., Ltd.; Hubei Huadan Pharmaceutical Technology Co., Ltd.; Hongjun Technology (Qianjiang) Co., Ltd.; and Zhongzhu Healthcare Holding Co., Ltd. We also thank the anonymous reviewers, senior program committee members, and area chairs for their constructive feedback.

\bibliography{aaai2027}

@article{shih2012brain,
  title={Brain-Computer Interfaces in Medicine},
  author={Shih, Jerry J and Krusienski, Dean J and Wolpaw, Jonathan R},
  journal={Mayo Clinic Proceedings},
  volume={87},
  number={3},
  pages={268--279},
  month={3},
  year={2012},
  publisher={Elsevier}
}

@article{alqudah2025review,
  title={A Review of Deep Learning for Biomedical Signals: Current Applications, Advancements, Future Prospects, Interpretation, and Challenges},
  author={Alqudah, Ali Mohammad and Moussavi, Zahra},
  journal={Computers, Materials and Continua},
  volume={83},
  number={3},
  pages={3753--3841},
  year={2025},
  issn={1546-2218},
  url={https://www.sciencedirect.com/science/article/pii/S1546221825004813}
}

@inproceedings{wang2024medformer,
  title={Medformer: A multi-granularity patching transformer for medical time-series classification},
  author={Wang, Yihe and Huang, Nan and Li, Taida and Yan, Yujun and Zhang, Xiang},
  booktitle={Advances in Neural Information Processing Systems (NeurIPS)},
  volume={37},
  pages={36314--36341},
  year={2024}
}

@inproceedings{nie2023time,
  title={A Time Series Is Worth 64 Words: Long-Term Forecasting with Transformers},
  author={Nie, Yuqi and Nguyen, Nam H and Sinthong, Phanwadee and Kalagnanam, Jayant},
  booktitle={International Conference on Learning Representations (ICLR)},
  year={2023}
}

@book{nunez2006electric,
  title={Electric Fields of the Brain: The Neurophysics of {EEG}},
  author={Nunez, Paul L and Srinivasan, Ramesh},
  edition={2nd},
  publisher={Oxford University Press},
  year={2006},
  isbn={9780195050387}
}

@inproceedings{zhao2020pairnorm,
  title={PairNorm: Tackling Oversmoothing in GNNs},
  author={Zhao, Lingxiao and Akoglu, Leman},
  booktitle={International Conference on Learning Representations (ICLR)},
  year={2020},
  url={https://openreview.net/forum?id=rkecl1rtwB}
}

@article{helbing1995social,
  title = {Social force model for pedestrian dynamics},
  author = {Helbing, Dirk and Moln\'ar, P\'eter},
  journal = {Phys. Rev. E},
  volume = {51},
  issue = {5},
  pages = {4282--4286},
  numpages = {0},
  year = {1995},
  month = {May},
  publisher = {American Physical Society},
  url = {https://link.aps.org/doi/10.1103/PhysRevE.51.4282}
}

@article{hegselmann2002opinion,
  title={Opinion Dynamics and Bounded Confidence: Models, Analysis and Simulation},
  author={Hegselmann, Rainer and Krause, Ulrich},
  journal={Journal of Artificial Societies and Social Simulation},
  volume={5},
  number={3},
  pages={1--33},
  year={2002},
  url = {https://www.jasss.org/5/3/2.html}
}

@article{helbing2000simulating,
  title={Simulating Dynamical Features of Escape Panic},
  author={Helbing, Dirk and Farkas, Ill{\'e}s and Vicsek, Tam{\'a}s},
  journal={Nature},
  volume={407},
  number={6803},
  pages={487--490},
  year={2000},
  publisher={Nature Publishing Group}
}

@article{lorenz2007continuous,
  title={Continuous Opinion Dynamics under Bounded Confidence: A Survey},
  author={Lorenz, Jan},
  journal={International Journal of Modern Physics C},
  volume={18},
  number={12},
  pages={1819--1838},
  year={2007},
  publisher={World Scientific},
  url={http://www.worldscinet.com/ijmpc/18/1812/S0129183107011789.html}
}

@article{bai2018empirical,
  title={An Empirical Evaluation of Generic Convolutional and Recurrent Networks for Sequence Modeling},
  author={Bai, Shaojie and Kolter, J Zico and Koltun, Vladlen},
  journal={arXiv preprint arXiv:1803.01271},
  year={2018},
  url={https://doi.org/10.48550/arXiv.1803.01271}
}

@article{ismail2019deep,
  title={Deep Learning for Time Series Classification: A Review},
  author={Ismail Fawaz, Hassan and Forestier, Germain and Weber, Jonathan and Idoumghar, Lhassane and Muller, Pierre-Alain},
  journal={Data Mining and Knowledge Discovery},
  volume={33},
  number={4},
  pages={917--963},
  year={2019},
  publisher={Springer}
}

@article{gu2023mamba,
  title={Mamba: Linear-Time Sequence Modeling with Selective State Spaces},
  author={Gu, Albert and Dao, Tri},
  journal={arXiv preprint arXiv:2312.00752},
  year={2023},
  url={https://doi.org/10.48550/arXiv.2312.00752}
}

@inproceedings{zhang2023crossformer,
  title={Crossformer: Transformer Utilizing Cross-Dimension Dependency for Multivariate Time Series Forecasting},
  author={Zhang, Yunhao and Yan, Junchi},
  booktitle={International Conference on Learning Representations (ICLR)},
  year={2023},
  url={https://mlanthology.org/iclr/2023/zhang2023iclr-crossformer/}
}

@inproceedings{liu2024itransformer,
 author = {Liu, Yong and Hu, Tengge and Zhang, Haoran and Wu, Haixu and Wang, Shiyu and Ma, Lintao and Long, Mingsheng},
 booktitle = {International Conference on Learning Representations},
 editor = {B. Kim and Y. Yue and S. Chaudhuri and K. Fragkiadaki and M. Khan and Y. Sun},
 pages = {11116--11140},
 title = {iTransformer: Inverted Transformers Are Effective for Time Series Forecasting},
 url = {https://proceedings.iclr.cc/paper_files/paper/2024/file/2ea18fdc667e0ef2ad82b2b4d65147ad-Paper-Conference.pdf},
 year = {2024}
}

@article{fan2025medgnn,
  title={MedGNN: Towards Multi-resolution Spatiotemporal Graph Learning for Medical Time Series Classification},
  author={Fan, Wei and Fei, Jingru and Guo, Dingyu and Yi, Kun and Song, Xiaozhuang and Xiang, Haolong and Ye, Hangting and Li, Min},
  journal={arXiv preprint arXiv:2502.04515},
  year={2025},
  url={https://arxiv.org/abs/2502.04515}
}

@inproceedings{liu2025softshape,
title={Learning Soft Sparse Shapes for Efficient Time-Series Classification},
author={Zhen Liu and Yicheng Luo and Boyuan Li and Emadeldeen Eldele and Min Wu and Qianli Ma},
booktitle={Forty-second International Conference on Machine Learning},
year={2025},
url={https://openreview.net/forum?id=B9DOjtj9xK}
}

@inproceedings{oono2020graph,
  title={Graph Neural Networks Exponentially Lose Expressive Power for Node Classification},
  author={Oono, Keisuke and Suzuki, Taiji},
  booktitle={International Conference on Learning Representations (ICLR)},
  year={2020},
  url={https://mlanthology.org/iclr/2020/oono2020iclr-graph/}
}

@article{dong2021attention,
  title={Attention is Not All You Need: Pure Attention Loses Rank Doubly Exponentially with Depth},
  author={Dong, Yihe and Cordonnier, Jean-Baptiste and Loukas, Andreas},
  journal={arXiv preprint arXiv:2103.03404},
  year={2021},
  url={https://arxiv.org/abs/2103.03404}
}

@article{srivastava2014dropout,
  title={Dropout: A Simple Way to Prevent Neural Networks from Overfitting},
  author={Srivastava, Nitish and Hinton, Geoffrey and Krizhevsky, Alex and Sutskever, Ilya and Salakhutdinov, Ruslan},
  journal={Journal of Machine Learning Research},
  volume={15},
  number={56},
  pages={1929--1958},
  year={2014},
  url={http://jmlr.org/papers/v15/srivastava14a.html}
}

@inproceedings{roy2007effective,
  title={The effective rank: A measure of effective dimensionality},
  author={Roy, Olivier and Vetterli, Martin},
  booktitle={2007 15th European Signal Processing Conference},
  pages={606--610},
  year={2007},
  url={https://ieeexplore.ieee.org/document/7098875}
}

@inproceedings{goodfellow2014generative,
  title={Generative Adversarial Nets},
  author={Goodfellow, Ian and Pouget-Abadie, Jean and Mirza, Mehdi and Xu, Bing and Warde-Farley, David and Ozair, Sherjil and Courville, Aaron and Bengio, Yoshua},
  booktitle={Advances in Neural Information Processing Systems (NeurIPS)},
  volume={27},
  pages={2672--2680},
  year={2014}
}

@article{alvarezestevez2022hmc,
  author = {Alvarez-Estevez, Diego and Rijsman, Roselyne},
  title = {{Haaglanden Medisch Centrum sleep staging database}},
  journal = {{PhysioNet}},
  year = {2022},
  month = mar,
  note = {Version 1.1},
  url = {https://doi.org/10.13026/t79q-fr32}
}

@article{khalighi2016isruc,
  title={ISRUC-Sleep: A comprehensive public dataset for sleep researchers},
  author={Khalighi, Sirvan and Sousa, Teresa and Santos, José Moutinho and Nunes, Urbano},
  journal={Computer Methods and Programs in Biomedicine},
  volume={124},
  pages={180--192},
  year={2016},
  issn={0169-2607},
  url={https://www.sciencedirect.com/science/article/pii/S0169260715002734}
}

@article{wagner2020ptbxl,
  title={PTB-XL, a large publicly available electrocardiography dataset},
  author={Wagner, Patrick and Strodthoff, Nils and Bousseljot, Ralf-Dieter and Samek, Wojciech and Schaeffter, Tobias},
  journal={Scientific Data},
  volume={7},
  number={1},
  pages={154},
  year={2020},
  url={https://doi.org/10.1038/s41597-020-0495-6}
}

@article{atzori2014electromyography,
  title={Electromyography data for non-invasive naturally-controlled robotic hand prostheses},
  author={Atzori, Manfredo and Gijsberts, Arjan and Castellini, Claudio and Caputo, Barbara and Mittaz Hager, Anne-Gabrielle and Elsig, Simone and Giatsidis, Giorgio and Bassetto, Franco and Müller, Henning},
  journal={Scientific Data},
  volume={1},
  number={140053},
  year={2014},
  url={https://doi.org/10.1038/sdata.2014.53}
}

@inproceedings{shoeb2010application,
  title={Application of machine learning to epileptic seizure detection},
  author={Shoeb, Ali and Guttag, John},
  booktitle={Proceedings of the 27th International Conference on Machine Learning (ICML)},
  pages={975--982},
  year={2010},
  isbn={9781605589077},
  publisher={Omnipress},
  address={Madison, WI, USA}
}

@mastersthesis{lopez2017automated,
  title={Automated interpretation of abnormal adult electroencephalograms},
  author={López, S.},
  school={Temple University},
  address={Philadelphia},
  year={2017},
  url={https://www.isip.piconepress.com/publications/ms_theses/2017/abnormal/}
}

@article{obeid2016temple,
  title={The Temple University Hospital EEG Data Corpus},
  author={Obeid, Iyad and Picone, Joseph},
  journal={Frontiers in Neuroscience},
  volume={10},
  pages={196},
  year={2016},
  url={https://doi.org/10.3389/fnins.2016.00196}
}

@inproceedings{vaswani2017attention,
  author    = {Vaswani, Ashish and Shazeer, Noam and Parmar, Niki and Uszkoreit, Jakob and Jones, Llion and Gomez, Aidan N. and Kaiser, {\L}ukasz and Polosukhin, Illia},
  title     = {Attention Is All You Need},
  booktitle = {Advances in Neural Information Processing Systems},
  volume    = {30},
  pages     = {5998--6008},
  publisher = {Curran Associates, Inc.},
  year      = {2017},
  url       = {https://proceedings.neurips.cc/paper_files/paper/2017/hash/3f5ee243547dee91fbd053c1c4a845aa-Abstract.html}
}

@inproceedings{guo2023contranorm,
  title={ContraNorm: A Contrastive Learning Perspective on Oversmoothing and Beyond},
  author={Guo, Xiaojun and Wang, Yifei and Du, Tianqi and Wang, Yisen},
  booktitle={The Eleventh International Conference on Learning Representations},
  year={2023},
  url={https://openreview.net/forum?id=SM7XkJouWHm}
}


\end{document}